\def\CAMERAREADY{1}
\def\ARXIVEXT{1}
\ifdefined\CAMERAREADY
  \documentclass[letterpaper]{article} 
  \usepackage{aaai2027}  
\else
  \documentclass[letterpaper]{article} 
  \usepackage[submission]{aaai2027}  
\fi
\usepackage[hyphens]{url}  
\usepackage{graphicx} 
\usepackage{natbib}  
\usepackage{caption} 
\usepackage{xr}

\usepackage{algorithm}
\usepackage{algorithmic}

\usepackage{booktabs}
\usepackage{colortbl}  
\usepackage{amsmath}
\usepackage{amssymb}

\newcommand{\std}[1]{{\scriptsize\,$\pm$#1}}

\usepackage{tikz}
\usetikzlibrary{arrows.meta,positioning,calc,shadows.blur,fadings}

\title{CodeRouteBench: A Quality-Constrained Benchmark for Cost-Optimal Model Routing in Coding Assistants}

\ifdefined\CAMERAREADY
\author{
    Ziheng Zou\textsuperscript{\rm 1}\thanks{Both contributed equally.}\thanks{Work done during an internship at Sangfor AI Infra Team.},
    Yijian Zhang\textsuperscript{\rm 1}\footnotemark[1]\footnotemark[2],
    Yiyuan Li\textsuperscript{\rm 2},
    Bingwei Chen\textsuperscript{\rm 2},
    Haohuan Fu\textsuperscript{\rm 1}\corresponding
}
\affiliations{
    \textsuperscript{\rm 1}Shenzhen International Graduate School, Tsinghua University\\
    \textsuperscript{\rm 2}Sangfor Technologies\\
    zouzh24@mails.tsinghua.edu.cn, zhangyi{}j25@mails.tsinghua.edu.cn\\
    liyiyuan@sangfor.com.cn, chenbw@sangfor.com.cn, haohuan@tsinghua.edu.cn
}
\else
\author{
    AAAI Press Anonymous Submission
}
\affiliations{
}
\fi

\newif\ifarxivext
\ifdefined\ARXIVEXT\arxivexttrue\fi

\ifdefined\CAMERAREADY
  \newcommand{\releasepolicy}{publicly release the full anonymized benchmark
  (\url{https://huggingface.co/datasets/SangforAI/CodeRouteBench}) and code.}
\else
  \newcommand{\releasepolicy}{will release either a public or controlled-access
  version depending on residual risk.}
\fi



\begin{document}

\nocopyright
\maketitle

\begin{abstract}
    Coding assistants increasingly route requests among large language models
    (LLMs) with different capabilities and inference costs, but existing code
    benchmarks primarily evaluate models rather than the per-request routing
    decisions required in deployment. We introduce \textbf{CodeRouteBench}, a
    benchmark for selecting the lowest-cost model whose response is judged
    substitutable for that of a strong reference model. The benchmark contains
    2{,}000 semantics-preserving, anonymized enterprise coding requests, each
    paired with responses from one reference and five candidate models. To
    evaluate heterogeneous, open-ended requests, we automatically induce 14 task
    categories and category-specific rubrics, and validate the resulting
    acceptability judgments against human annotations, obtaining $91.7\%$
    agreement and a Cohen's $\kappa$ of $0.807$. Across 13 routing strategies,
    at least one lower-cost candidate is acceptable for $89.2\%$ of requests
    under our reference-quality criterion, but request-only routing remains
    difficult. At a
    $10\%$ violation budget, the strongest learned router saves $46\%$ of
    reference-model cost and reaches AIQ $0.878$---the normalized area under
    the cost--quality frontier---against $96.99\%$ for an oracle permitted
    the same violation budget; a zero-violation oracle saves $82.24\%$ at
    AIQ $0.9716$. Structured task descriptors match or slightly exceed text
    embeddings: on this benchmark, richer request representations add no
    routing signal beyond a few structured fields.
\end{abstract}

\ifdefined\CAMERAREADY
\begingroup
  \def\UrlBigBreaks{\do\/}
  \def\UrlBreaks{\do\/\do\.}
  \def\UrlNoBreaks{\do\(\do\[\do\{\do\<\do\-}
  \def\UrlOrds{\do\*\do\-\do\~\do\'\do\"\do\-\do\:}
  \begin{links}
    \link{Code}{https://github.com/sangfor-ai-infra-research/CodeRouteBench}
    \link{Dataset}{https://huggingface.co/datasets/SangforAI/CodeRouteBench}
    \ifarxivext\else
    \link{Extended version}{https://arxiv.org/abs/2612.10245}
    \fi
  \end{links}
\endgroup
\fi

\section{Introduction}

\begin{figure*}[t]
\centering
\includegraphics[width=\textwidth]{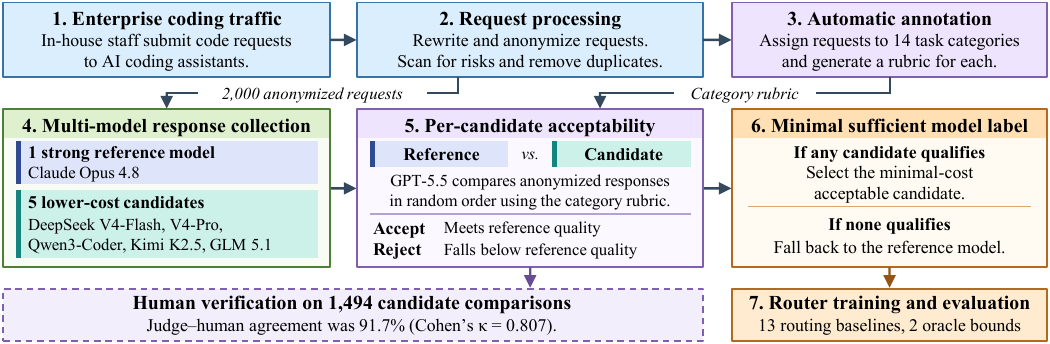}
\caption{CodeRouteBench construction and evaluation. A pairwise judge
compares each candidate response with the reference using a category-specific
rubric. We check a sample of these judgments against human annotations and
derive the minimal sufficient model for each request from candidate
acceptability and cost. The resulting labels support router training and
evaluation.}
\label{fig:pipeline}
\end{figure*}

Modern coding assistants dispatch requests across multiple backend LLMs
that vary widely in capability and cost. High-capability models tend to
give more reliable answers but at higher inference cost and latency;
low-cost models suffice for simple or low-risk requests at much lower cost,
but may fail on requests demanding deep reasoning,
cross-file context, or strict correctness. The deployment
question is therefore not which model is strongest, but which minimal-cost
model satisfies the quality constraint on a given request.

Existing code benchmarks---spanning function-level generation, competitive
programming, and repository-level software
engineering~\citep{chen2021evaluating,austin2021program,hendrycks2021measuring,liu2024your,jimenez2024swebench,jain2024livecodebench,zhuo2024bigcodebench}---measure
absolute model capability through pass rates or preference
scores. They do not inform which model a request should be routed to in a
multi-model deployment.

We present CodeRouteBench, a cost-aware
routing benchmark for the enterprise coding-assistant setting. We formalize code-model routing as
\emph{reference-quality-constrained minimal sufficient model selection}:
given a request, a
reference model, and lower-cost candidates, a judge model
decides whether candidate responses can substitute for the reference's.
A candidate is \emph{acceptable} if its response meets the
reference-quality requirement; the routing label is
the minimal-cost acceptable model, falling back to the reference when no
lower-cost candidate qualifies.

The benchmark draws on real enterprise code requests, rewritten and
anonymized, each answered by one reference and five candidate models
covering a broad cost--capability range.
Because such requests span debugging, explanation, security analysis, and
more, we discover task categories automatically and generate a per-category
rubric, so the judge scores each request against task-specific criteria.
Figure~\ref{fig:pipeline} illustrates the benchmark construction and evaluation pipeline.

Our experiments expose a \emph{difficulty frontier}: at least one lower-cost
candidate is acceptable for $89.2\%$ of requests, yet the minimal sufficient
model is barely predictable from the request alone. No request-side representation we
test reveals it---neither surface cues such as length or difficulty keywords,
nor neural embeddings. Consequently the strongest learned router recovers
only $46\%$ of reference-model cost, against $97\%$ for an Oracle permitted
the same violation budget---a frontier we characterize but do not resolve.

Our main contributions are:

\begin{enumerate}
\item We formalize code-model routing as
reference-quality-constrained minimal sufficient model selection and
present CodeRouteBench, a benchmark for cost-optimal routing over
real enterprise code requests.
\item We construct a dataset of 2,000 code
requests with multi-model responses, category-level rubric generation, 
and reference-quality substitutability 
judging, enabling deployment-oriented evaluation of routing strategies.
\item Evaluating 13 routing strategies against two oracle upper bounds, we
expose a \emph{difficulty frontier} in code-model routing: most requests
can be safely served by a low-cost model, yet no request-side method
reliably identifies which ones. A router given only a few structured task
descriptors matches or slightly exceeds text embeddings, so richer request
representations add no routing signal beyond those fields.
\end{enumerate}

\section{Problem Formulation}
\label{sec:problem}

We formalize code-model routing as a request-level decision problem:
given a code request, select the minimum-cost model whose response
reaches a reference-quality standard. Full notation and the cost formula
are in Appendix~\ref{app:formal}\ifdefined\CAMERAREADY\ifarxivext\else\footnote{All
appendices are provided in the extended version.}\fi\fi.

\subsection{Reference-Quality Constraint}
\label{sec:refquality}

Let $x$ denote a code-related user request and
$M=\{m_0,m_1,\ldots,m_K\}$ the model pool, where $m_0$ is a strong
reference model and $m_1,\ldots,m_K$ are lower-cost candidates.\footnote{The
model pool and token prices are listed in
Appendix~\ref{app:impl}.} Each
model $m_i$ incurs an invocation cost $c(m_i,x)$ determined by
input/output token pricing (Appendix~\ref{app:cost}).

CodeRouteBench uses the reference model's response as a quality anchor
rather than absolute ground truth. For request $x$, let $y_0$ be the
reference response and $y_i$ the candidate response. Each candidate has a
latent true acceptability $a_i^\star(x)\in\{0,1\}$---whether its response
could genuinely substitute for the reference on the task-specific quality
dimensions---which is not directly observable. The judge provides an
estimate of it:
\begin{equation}
a_i(x) = \mathbb{I}\!\left[J(x, y_0, y_i, r_{C(x)})=\textsf{accept}\right],
\end{equation}
where $C(x)$ is the automatically discovered category and $r_{C(x)}$ its
rubric. A candidate is judged acceptable ($a_i=1$) if it reaches reference
quality on the key rubric dimensions, not if it reproduces the reference
verbatim. The judge is an imperfect estimator of $a_i^\star$;
Section~\ref{sec:quality-control} quantifies the residual against human
annotations.

\subsection{Minimal Sufficient Model Label}
\label{sec:mslabel}

The acceptable model set for request $x$ is
\begin{equation}
A(x) = \{m_i \in M\setminus\{m_0\} \mid a_i(x)=1\}\cup\{m_0\},
\end{equation}
with $m_0$ included as the always-valid fallback. The
\emph{oracle policy} is the cost-minimizing choice under full information:
\begin{equation}
m^*(x) = \arg\min_{m_i\in A(x)} c(m_i,x).
\end{equation}
We call $m^*(x)$ the \emph{minimal sufficient model}. It is not deployable:
computing $A(x)$ requires the candidate responses and the judge, none of
which are available at routing time. It serves two roles: as the
per-request supervision label in CodeRouteBench, and as the oracle policy a
router approximates---the reference against which we measure the routing
gap.

At test time, a router $R$ selects $\hat{m}(x)=R(x)\in M$ from the request
text alone, without $A(x)$. Its deployment objective is to minimize expected
cost under a quality-violation budget:
\begin{equation}
\min_{R}\ \mathbb{E}_{x}\!\left[c(R(x),x)\right]
\quad\text{s.t.}\quad
\mathbb{P}_{x}\!\left[R(x)\notin A(x)\right]\le\tau,
\label{eq:objective}
\end{equation}
where $\tau$ is the tolerated violation rate; at $\tau=0$, $m^*$ is the
solution to the full-information relaxation of Eq.~\eqref{eq:objective}. We
evaluate this objective empirically on the held-out test set, sweeping $\tau$
to trace each router's cost--quality frontier. The
willingness-to-pay parameter of the shared decision
layer~\citep{hu2024routerbench} corresponds to the Lagrange multiplier of
this violation constraint (Appendix~\ref{app:wtp}); metrics are defined
in Section~\ref{sec:metrics}.

\section{CodeRouteBench Construction}
\label{sec:construction}

We build CodeRouteBench in four stages: anonymizing raw enterprise
coding-assistant traffic, collecting multi-model responses, category-aware
judging, and assigning minimal sufficient model labels.

\subsection{Data Source and Request Processing}
\label{sec:data-processing}

The requests are code-related questions submitted by in-house staff during
daily work with AI coding assistants. Compared with hand-crafted coding
benchmarks, they mix incomplete context, code snippets, error logs,
environment descriptions, and engineering constraints---the noise and
ambiguity of real deployment traffic.

Every raw request undergoes LLM-assisted semantic-preserving rewriting
and anonymization, replacing identifiable information such as names, paths,
credentials, and addresses while preserving the coding-task intent and
context structure. Quality checks then filter non-code-related and
duplicate samples, and remove those with residual sensitive information,
distorted semantics, or unclear goals.

\subsection{Multi-Model Response Collection}
\label{sec:responses}

For each anonymized request, we query one strong reference model
(Claude Opus 4.8) and five lower-cost candidates
(DeepSeek V4-Flash, DeepSeek V4-Pro, Qwen3-Coder, Kimi K2.5, and GLM 5.1)
under a shared system prompt and generation configuration. We log input/output token
counts and per-call cost for each invocation.

\subsection{Automatic Category and Rubric Annotation}
\label{sec:annotation}

Different request types demand different quality dimensions (e.g.,
root-cause accuracy for debugging vs.\ coverage for test generation), which
a single generic standard would miss. 

We run a three-stage automatic annotation pipeline before judging. It
induces a stable coarse taxonomy (14 categories, including a fallback) and
a capability-tag vocabulary from a sampled subset; for each category it
produces \emph{category-level rubric dimensions} naming the quality
aspects a judge should check. All requests are then aligned to this
fixed taxonomy, so requests of the same type are judged against one
inspectable rubric. To avoid evaluation leakage, rubrics
are derived from requests and category metadata only, without responses.
Beyond anchoring the judge's rubric, these categories also support
downstream routability analysis.

The distribution of requests across the 14 categories is reported in
Appendix~\ref{app:taxonomy}. Complexity is
similarly well-distributed (57.0\% medium, 25.8\% high, 17.2\% low) and
cross-cuts category rather than aligning with it: a single category such as
Code Generation spans all three complexity levels. Enterprise code requests
are thus heterogeneous in both task type and difficulty.

\subsection{Reference-Quality-Constrained Substitutability Judging}
\label{sec:judging}

For each candidate response, an LLM judge (GPT-5.5, held separate from the
routed model pool) receives the request, the
category rubric, and the reference and candidate responses. The
acceptability criteria follow
Section~\ref{sec:refquality}: a candidate passes if it meets
reference quality on the rubric dimensions, regardless of surface
differences. The two responses are placed into anonymized slots
(``Response A/B''), with the reference in a randomly chosen slot, and the
judge is not told which is which. Each candidate is judged once; the
verdict maps back to its acceptability via the hidden assignment
(Appendix~\ref{app:judge}).

\subsection{Label Generation and Visibility}

After judging, we assign each request its minimal sufficient model
label---the minimal-cost candidate reaching reference quality, or the
reference model if none qualifies (Section~\ref{sec:mslabel}). The information
available at each stage (construction, training, testing) is summarized
in Appendix~\ref{app:impl}.

\subsection{Quality Control}
\label{sec:quality-control}

Label reliability rests on quality control at several stages: entry-stage
filtering (Section~\ref{sec:data-processing}), anomaly detection during response
collection, and human verification of judge--human agreement.
Human verification on 1{,}494 candidate comparisons yields 91.7\% agreement
(Cohen's $\kappa = 0.807$). The disagreement is asymmetric: the judge
rejects candidates the human accepts 4$\times$ more often than the reverse
(6.6\% vs.\ 1.7\%). Agreement is
consistent across models (per-model $\kappa$ ranging 0.742--0.833:
Qwen3-Coder 0.833, V4-Flash 0.830, GLM 5.1 0.802,
V4-Pro 0.772, Kimi K2.5 0.742).

\begin{figure}[t]
\centering
\includegraphics[width=\columnwidth]{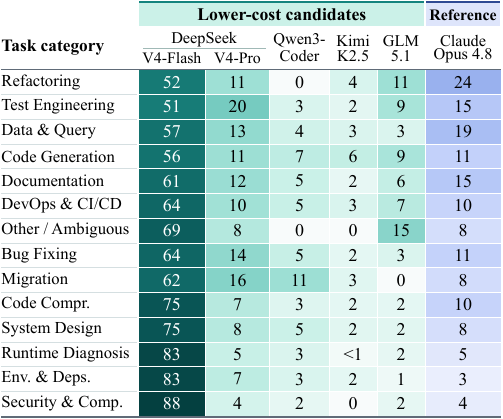}
\caption{Distribution of the minimal sufficient model by request category,
$P(m^* \mid C)$ (\%). Full category names appear in Appendix~\ref{app:taxonomy}.}
\label{fig:heatmap}
\end{figure}

The constructed benchmark exhibits substantial routability variance
across categories: Figure~\ref{fig:heatmap} reports the
minimal-sufficient-model distribution per category,
$P(m^*\!\mid\!C)$, characterizing where cost-reduction potential is
concentrated. This variance is analyzed as a routing finding in
Section~\ref{sec:cost-capability} and detailed per category in
Appendix~\ref{app:results}.

\section{Experimental Setup}
\label{sec:setup}

We evaluate every router in the \emph{front-end} setting: it sees only the
anonymized request text and must commit to a model \emph{before} any backend
generation, with no candidate output or verifier signal to draw on. This is
the hardest case operationally, the setting a live coding assistant actually
runs in.

\subsection{Data Split and Input Constraints}

We use a 70/30 train/test split stratified by request category and report
every result as mean\,$\pm$\,standard deviation over five independent
stratified splits with fixed seeds. Model configurations, hyperparameters,
split seeds, and the willingness-to-pay grid are detailed in
Appendix~\ref{app:impl}; computing infrastructure and software versions are
in Appendix~\ref{app:infra}.

\subsection{Routing Baselines}

We compare 13 deployable routing baselines---static, heuristic, and
learned---against two non-deployable ground-truth upper bounds, grouped by
these categories in Table~\ref{tab:main}. The learned routers reimplement established
methods on our data: C-RoBERTa cluster
follows RouterEval~\citep{huang2025routereval}, EmbedLLM-MF follows
EmbedLLM~\citep{zhuang2024embedllm}, and Avengers-Pro follows
\citet{zhang2025beyond}; the embedding kNN and MLP routers follow
RouterBench~\citep{hu2024routerbench}, and we add Ridge and GBDT variants to
complete the function-class coverage. The heuristic routers key off simple
request features---character length or difficulty keywords---by a fixed
rule, while the static baselines (always-reference, always-min-cost, random)
ignore the request entirely. We additionally implement the Metadata router,
a learned router that fits on the structured code metadata derived from the text
rather than on the raw request. We use precomputed request-derived features
and report downstream model costs, excluding feature-extraction overhead
for both metadata and embedding routers (Appendix~\ref{app:impl}).
The two upper bounds consume ground-truth acceptability and
cannot be run in deployment; they mark the ceiling each class of
method could reach. \emph{Oracle} selects the true minimal sufficient
model and bounds any front-end router. \emph{Oracle-cascade} queries models
cheap-to-strong and stops at the first output the true label marks
acceptable, so it bounds what a \emph{post-generation} cascade could
achieve---a realizable cascade would replace the true stopping signal with
a learned, imperfect verifier and fall short of this bound.

To keep the comparison about the routing signal rather than the decision
rule, the learned routers share a single design: each is trained purely to
predict per-candidate acceptability, and cost enters only at decision time
through a common willingness-to-pay rule using each model's mean generation
cost on the training partition (Appendix~\ref{app:wtp}). This
mirrors the RouterBench protocol~\citep{hu2024routerbench}, so that
differences reflect what each router extracts from the request, not how
aggressively it trades cost for quality. Avengers-Pro is the one exception,
folding cost directly into its routing score.

\subsection{Evaluation Metrics}
\label{sec:metrics}

CodeRouteBench scores a router on three axes at once: whether it names the
right model (Cost-Optimal Rate, CO~Rate), how much cost it saves (Saving),
and whether it matches
the required quality (Violation and Over-route rate); AIQ, the normalized area under the
cost--quality frontier, summarizes the whole trade-off. Table~\ref{tab:main}
reports Saving, Violation, and AIQ; CO~Rate and Over-route appear in the
complete tables in Appendix~\ifarxivext
\ref{app:results} (Tables~\ref{tab:budgetfree} and~\ref{tab:tunable})%
\else
\ref{app:full-metrics}%
\fi. Full definitions are
in Appendix~\ref{app:formal}.

No single scalar is sufficient, because a router's saving and violation
rate are two ends of one trade-off: any router can drive saving up by
routing more requests to cheap models, at the cost of more violations. The
Cost-Optimal Rate does not resolve this either---it demands an exact hit of
the minimal-cost acceptable model, so a router that picks an acceptable but
slightly costlier model scores no better than one picking a violating cheap
model, though the two differ entirely in deployment. We therefore compare
routers by \textbf{AIQ}:
operating-point-independent, it is fair across routers at different points
on the trade-off.

To report scalar metrics for a tunable router, we fix a violation budget
$\tau$, sweep its willingness-to-pay parameter, and select the operating
point where the violation rate equals $\tau$. The main results use
$\tau{=}10\%$; the full metric set at the stricter $\tau{=}5\%$ is reported in
Appendix~\ifarxivext
\ref{app:results} (Table~\ref{tab:tunable})%
\else
\ref{app:full-metrics}%
\fi. Static and
heuristic routers have no such knob and are reported at their single
intrinsic operating point.

\section{Results and Analysis}
\label{sec:results}

\subsection{Main Routing Results}

Over the full 2{,}000-request benchmark, the minimal sufficient model,
ordered from cheapest to most expensive, is V4-Flash for $66.0\%$
of requests, V4-Pro for $10.3\%$, Qwen3-Coder for
$4.5\%$, Kimi K2.5 for $3.0\%$, GLM 5.1 for $5.1\%$, and
Opus 4.8, the reference, for $11.0\%$. Two-thirds are best
served by the cheapest candidate, but $11.0\%$ still require the
reference---at $167\times$ the cost of V4-Flash
(Section~\ref{sec:cost-quality})---and $22.9\%$ a mid-tier candidate.
The headroom is thus real but bounded: a router that blindly sends
everything cheap would violate quality on a third of traffic.

Table~\ref{tab:main} compares routing strategies on the test set.
Since Saving and Violation are read at each group's operating point
(Section~\ref{sec:setup}), only AIQ is comparable across groups; we bold
it accordingly.
\begin{table}[t]
\centering
{\small
\begin{tabular}{@{}lccc@{}}
\toprule
 & Saving $\uparrow$ & Violation $\downarrow$ & AIQ $\uparrow$ \\
\midrule
\multicolumn{4}{@{}l}{\emph{Static baselines (intrinsic operating point)}} \\
Always Reference       & .00 & .00 & .836\std{.009} \\
Always Min-Cost        & .99 & .33 & .836\std{.009} \\
Random                 & .78 & .27 & .829\std{.009} \\
\midrule
\emph{Single-model frontier} & --- & --- & .854\std{.008} \\
\midrule
\multicolumn{4}{@{}l}{\emph{Heuristic routers (intrinsic operating point)}} \\
Length-based           & .94 & .33 & .827\std{.010} \\
Keyword                & .93 & .30 & .839\std{.014} \\
\midrule
\multicolumn{4}{@{}l}{\emph{Learned routers (front-end, scalars at $\tau$)}} \\
Metadata (Ridge)       & \textbf{.46} & .10 & \textbf{.878}\std{.003} \\
Embedding (MLP)        & .38 & .10 & .857\std{.011} \\
Embedding (kNN)        & .41 & .10 & .859\std{.009} \\
Embedding (Ridge)      & .38 & .10 & .856\std{.007} \\
Embedding (GBDT)       & .44 & .10 & .866\std{.010} \\
C-RoBERTa cluster      & .38 & .10 & .860\std{.006} \\
EmbedLLM-MF            & .37 & .10 & .849\std{.010} \\
Avengers-Pro$^{\dagger}$ & .35 & .10 & [.851]\std{.007} \\
\midrule
\multicolumn{4}{@{}l}{\emph{Reference upper bounds (zero violations)}} \\
\rowcolor{gray!15} Oracle-cascade         & .74 & .00 & .958\std{.006} \\
\rowcolor{gray!15} Oracle                 & .82 & .00 & \textbf{.972}\std{.004} \\
\bottomrule
\end{tabular}

{\small \textsuperscript{\dag} Avengers-Pro has no unified willingness-to-pay
knob---its frontier is swept over a mixing weight---so its AIQ (bracketed) is
not strictly comparable. Always Reference and Always Min-Cost collapse to a
point and thus share one AIQ.}
}
\caption{Main routing results (over 5 stratified splits; sample standard
deviations for AIQ). Learned-router scalars are interpolated on each test
frontier at $\tau{=}10\%$; other methods use their intrinsic points
(Appendix~\ref{app:results}). Gray rows are the offline zero-violation
references.}
\label{tab:main}
\end{table}
The single-model frontier---the best cost--quality any single fixed model
attains without routing---reaches AIQ $0.854$, the anchor any router must
beat. The strongest learned front-end router attains AIQ $0.878$, exceeding
the single-model frontier ($0.854$) while remaining well below both the
Oracle ($0.972$) and Oracle-cascade ($0.958$); the weakest, EmbedLLM-MF,
falls marginally below the frontier at $0.849$.

Two findings anchor the rest of the section. \emph{First, surface form is a
weak proxy for model demand.} Both surface-feature heuristics land below the
single-model frontier: routing by prompt length reaches AIQ $0.827$, and a hand-built
difficulty-keyword count---a more semantic cue---only $0.839$. A
long error log may need only a one-line fix, a terse prompt may hide deep
cross-file reasoning, and difficulty keywords appear in easy and hard
requests alike.
\emph{Second, semantic learned routers offer limited gains, and richer
inputs do not help more.} Every embedding-based router lies within a narrow AIQ
band ($0.849$--$0.866$), spanning linear, local, smooth-neural, and
boosted-tree function classes alike, and a richer text representation
yields no additional routing signal beyond a handful of structured fields
(Section~\ref{sec:cost-capability}). Under a production-grade budget ($\tau{=}10\%$
violations), the strongest learned router recovers $46\%$ of reference-model
cost, against $97\%$ for an Oracle permitted the same violation budget.
It is this
gap that the rest of the section dissects.

\subsection{Cost--Quality Trade-off}
\label{sec:cost-quality}

\begin{figure*}[t]
\centering
\includegraphics[width=\textwidth]{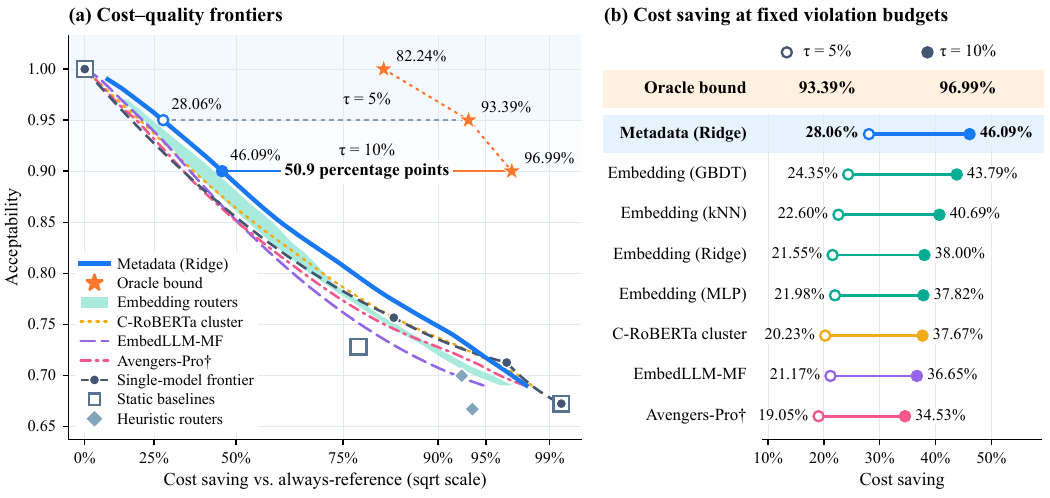}
\caption{Cost--quality trade-offs averaged over five test splits.
\textbf{(a)} Router operating points and frontiers, with cost saving on a
square-root scale. The shaded region spans the four embedding-based fitters.
\textbf{(b)} Cost savings for each router and the Oracle at violation budgets
of $5\%$ and $10\%$.}
\label{fig:frontier-gap}
\end{figure*}

Figure~\ref{fig:frontier-gap}(a) resolves the AIQ column into its underlying
cost--quality curves, bounded by the single-model frontier and the Oracle.
Only the learned routers trace a continuous frontier---narrowly above the
single-model anchor yet well short of the Oracle---whereas the heuristic and
static baselines reduce to isolated operating points. Within the embedding
family, the four fitters (linear, local, smooth-neural, and boosted-tree)
coincide in a single narrow envelope, so the function class does not displace it.

Across all eight learned routers (Figure~\ref{fig:frontier-gap}(b)), cost
savings range from $19.05\%$ to $28.06\%$ at $\tau{=}5\%$ and from
$34.53\%$ to $46.09\%$ at $\tau{=}10\%$. At the latter budget, Metadata
(Ridge) trails the Oracle by $50.9$ percentage points ($46.09\%$ vs.\
$96.99\%$). The Oracle saves $93.39\%$ at $\tau{=}5\%$ and $82.24\%$ at
zero violations. Heuristic routers admit no such budget: each sits
at a single $30$--$33\%$ violation point---well above any production
threshold---attaining its $>90\%$ saving only there.

\begin{figure}[t]
\centering
\includegraphics[width=\columnwidth]{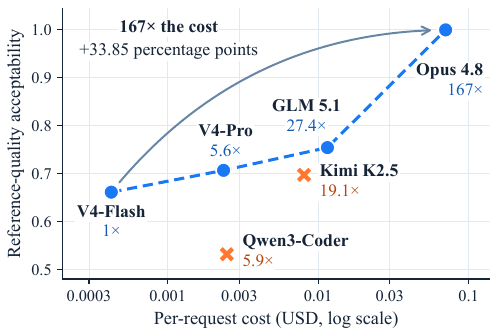}
\caption{Reference-quality acceptability vs.\ mean per-request cost across
all 2{,}000 requests (log scale). Cost multiples are relative to V4-Flash.}
\label{fig:cost-accept}
\end{figure}

Price does not track capability. Four of the six models---V4-Flash,
V4-Pro, GLM 5.1, and the reference---lie on the cost--acceptability Pareto
frontier (Figure~\ref{fig:cost-accept}). Qwen3-Coder costs about $5\%$ more
than V4-Pro but has lower acceptability ($0.53$ vs.\ $0.71$). Kimi K2.5
costs $3.4$ times as much as V4-Pro at comparable acceptability. Moving
from V4-Flash to V4-Pro yields the largest acceptability gain per dollar,
$4.6$ times that of the next-best upgrade. The reference costs $167$ times
as much as V4-Flash and raises acceptability by $33.85$ percentage points.

\subsection{Semantics Reveal Task, Not Model Demand}
\label{sec:cost-capability}

\begin{figure}[t]
\centering
\includegraphics[width=\columnwidth]{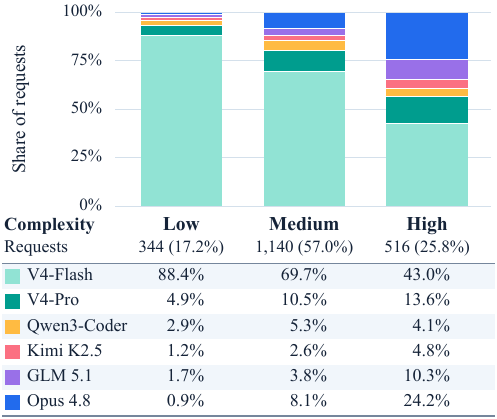}
\caption{Distribution of the minimal sufficient model ($m^*$) within each
request complexity tier.}
\label{fig:mstar-mix}
\end{figure}

Request complexity shifts the distribution of model demand but does not
uniquely determine the minimal sufficient model. Even in the high-complexity
tier, V4-Flash is optimal for $43.0\%$ of requests, while the reference is
optimal for $24.2\%$ (Figure~\ref{fig:mstar-mix}).

Stronger request-side representations fare no better. Two learned routers in
Table~\ref{tab:main} use the same Ridge predictor
and cost-aware decision layer, differing only in their inputs. The
embedding routers encode the
request text into a dense neural vector; the Metadata router
uses only structured descriptors---self-contained flag, complexity,
and task category---extracted from the request by the
phase-1 classifier rather than the raw text. The
Metadata router matches or slightly exceeds every embedding router
(AIQ $0.878$ vs.\ $0.849$--$0.866$; saving $0.46$ vs.\ $0.37$--$0.44$
at $\tau{=}10\%$), an advantage that persists across fitter families beyond
the Ridge predictor shown here (\ifarxivext Table~\ref{tab:meta-fitters}\else Appendix~\ref{app:meta-fitters}\fi). On this
corpus and model pool, the text encoders we tested extract no routing
signal beyond what a handful of structured descriptors already capture.

A request's semantics---as encoded by a sentence
embedding~\citep{reimers2019sentence}---identify its task, not the model it
needs: an SVM on the E5 embedding~\citep{wang2022e5} predicts a request's task
category at $0.600$ accuracy, far
above the $0.184$ majority baseline. Yet this signal does not
translate into routing performance. Request semantics thus
reveal the task far more than the model
demand: the model a request needs depends on dimensions that vary
\emph{within} a category---reasoning depth, cross-file dependency, and
implicit correctness constraints.

Self-contained and
non-self-contained requests differ nearly $4\times$ in reference-model
demand while sharing categories, so requests near-identical in
topic---neighbors in embedding space---can require
different models. This divergence persists within individual
neighborhoods: the minimal sufficient model over a request's $20$
nearest neighbors carries $1.44$ bits of label entropy, only marginally
below the $1.66$-bit global marginal, and a higher-capacity $768$-dimensional
encoder does not lower it ($1.47$ bits). Routability varies across task categories.
V4-Flash suffices for $83$--$88\%$ of security, dependency, and diagnostic
requests, whereas $15$--$24\%$ of refactoring, data-query, and
test-engineering requests require the reference model
(Figure~\ref{fig:heatmap}).

\subsection{Where Routing Is Hard: Error Structure}

The difficulty frontier also shapes where routing decisions bite.
Partitioning requests by candidate-pool acceptability, only
\textbf{$49.5\%$} are contested---some candidate is acceptable and some is
not; the rest are settled in advance, $39.7\%$ served by \emph{every}
candidate and $10.8\%$ by the reference alone. A router's choice therefore
affects \emph{quality} only on this contested half, where difficulty in turn
governs its two error modes (kNN router at $\tau{=}10\%$). \emph{Under-routing}
(selecting an unacceptable model) rises with
complexity---$5.9\%$, $10.3\%$, $12.2\%$ across low, medium, and high
tiers---concentrating on the hard requests a router most needs to
catch. \emph{Over-routing} (an acceptable but costlier-than-necessary model)
is the dominant residual: to hold violations at $\tau$, the kNN router
over-routes on $71\%$ of requests, hedging upward wherever it cannot resolve
difficulty and trading cost for safety.

\section{Related Work}
\label{sec:related}

\subsection{Code-LLM Evaluation Benchmarks}

Code-LLM evaluation has progressed from function-level generation
(HumanEval~\citep{chen2021evaluating}, MBPP~\citep{austin2021program},
BigCodeBench~\citep{zhuo2024bigcodebench}) through contamination-aware
live benchmarks~\citep{liu2024your,jain2024livecodebench} to
repository-level issue resolution (SWE-bench~\citep{jimenez2024swebench}).
These benchmarks measure absolute
capability on fixed task sets. CodeRouteBench instead targets a
deployment question: for a given enterprise request, which model
offers the most cost-efficient substitution without quality loss?

\subsection{LLM Routing and Cost-Aware Inference}

Multi-model routing reduces inference cost by selecting among models
per query. Representative methods include cascade strategies
\citep{chen2023frugalgpt}, quality-aware binary routing
\citep{ding2024hybrid,ong2024routellm}, and meta-modeling that predicts
per-query performance from request features
\citep{vsakota2024fly}. Cascade strategies query models cheap-to-strong and
rely on a trained verifier to decide whether each output is acceptable
before escalating; their cost--quality trade-off is therefore bounded by
that verifier's accuracy. RouterBench~\citep{hu2024routerbench} and
LLMRouterBench~\citep{li2025llmrouterbench} provide large-scale
benchmarks covering hundreds of thousands of inference outcomes across
diverse models and datasets. Both include code tasks, but only as
standardized academic or competition benchmarks graded by pass@k---MBPP in
RouterBench, and HumanEval/MBPP/LiveCodeBench/SWE-bench in LLMRouterBench.
Some recent benchmarks move routing into agentic settings and
likewise derive sufficiency from execution:
TwinRouterBench~\citep{yang2026twinrouterbench} assigns execution-verified
target tiers, and CodeRouterBench~\citep{zhou2026agentasarouter} compares
routers by cumulative regret over verified per-task scores.

CodeRouteBench differs in three ways. First, CodeRouteBench routes
\emph{real enterprise requests} carrying code snippets, error logs, and
library context, not self-contained problems. Second, because many code
tasks (explanation, refactoring, security) have no unique gold answer, it
defines labels by \emph{reference-quality substitutability} rather than
execution-verified correctness. Third, it assigns a \emph{multi-candidate
minimal-sufficient} label over a graded cost ladder instead of binary
strong/weak routing, matching what a multi-backend serving system must
predict.

\subsection{LLM-as-a-Judge and Automatic Evaluation}

LLM-as-a-judge is widely used for response evaluation and model
comparison~\citep{zheng2023judging}, though position bias and
self-enhancement remain known concerns. CodeRouteBench uses a judge not
to rank models globally but to decide per-request substitutability. To
handle heterogeneous code tasks, we generate category-level rubrics and
apply randomized-slot presentation with human verification to
control bias.

\section{Limitations and Responsible Release}
\label{sec:limitations}

CodeRouteBench has two main limitations, and we close with our release
stance.
First, it derives every label from two design choices: it uses the
reference model's response as the quality anchor rather than an absolute
ground truth, and it obtains acceptability from an automatic judge.
Including the reference model as a fallback is a routing convention rather
than a guarantee of functional correctness. For
open-ended requests with no unique gold answer, label quality therefore
depends on the reference response and the judge's verdict. We reduce judge--human disagreement through category-level rubrics and
randomized-slot presentation, and we quantify the residual by human
verification: agreement reaches $\kappa=0.807$
(Section~\ref{sec:quality-control}).

Second, both the request distribution and the model pool are specific: the
enterprise-origin requests bring realism but limit generalization to other
coding contexts, and the routing labels are defined against one fixed set of
six models. A different candidate pool would shift the minimal sufficient
labels and the achievable savings. Future work can extend coverage to more
organizations, development scenarios, and model pools.

Finally, because data originates from real enterprise requests, all
samples undergo LLM-assisted rewriting and anonymization with manual
spot-checks. Samples that cannot be safely anonymized or are
semantically distorted are removed. We treat privacy protection as risk
reduction rather than perfect anonymization and \releasepolicy

\section{Conclusion}
\label{sec:conclusion}

We presented CodeRouteBench, a cost-aware routing benchmark for enterprise
coding assistants. Rather than asking which model is strongest, it asks
which model each request minimally needs, and formalizes this as
reference-quality-constrained minimal sufficient model selection---for each
request, choosing the minimal-cost candidate that can substitute for a
strong reference---over rewritten, anonymized real enterprise requests.

Our experiments expose a difficulty frontier: although at least one lower-cost
candidate is acceptable for $89.2\%$ of requests, the
minimal sufficient model is barely predictable from request-side features.
Using only structured task descriptors, the strongest learned router reaches
AIQ $0.878$, exceeding the single-model frontier ($0.854$); the
embedding routers span $0.849$--$0.866$, and surface heuristics fall below
the frontier. At a $10\%$ violation budget the strongest learned router saves
$46\%$ of reference-model cost, while an offline Oracle permitted the same
violation budget saves $97\%$ ($82\%$ at zero violations). By quantifying both
the potential and the present limits of request-side routing, CodeRouteBench
turns this gap into a measurable target for deployment-oriented, cost-aware
model routing.
\ifdefined\CAMERAREADY
\section*{Acknowledgments}
Sangfor Technologies provided funding, computing resources, and the
experimental environment for this work.
\fi

\clearpage
\begin{center}\Large\bfseries Appendix\end{center}
\vspace{1em}

\appendix
\section{Formal Definitions and Metrics}
\label{app:formal}

This appendix gives the complete notation, cost formula, and evaluation
metric definitions referenced by the main paper.

\subsection{Notation}

Table~\ref{tab:notation} summarizes the notation used throughout.

\begin{table}[ht]
\centering
{\small
\begin{tabular}{@{}ll@{}}
\toprule
Symbol & Meaning \\
\midrule
$x$          & A coding-related user request \\
$X$          & A set of coding requests \\
$M$          & The model pool \\
$m_0$        & The reference model \\
$m_i$        & The $i$-th candidate model \\
$y_0$        & The reference model's response \\
$y_i$        & Candidate model $m_i$'s response \\
$C(x)$       & The task category assigned to request $x$ \\
$r_{C(x)}$   & The category-level rubric for the category of $x$ \\
$J$          & The judge process \\
$a_i^\star(x)$ & Latent true acceptability of $m_i$ on $x$ \\
$a_i(x)$     & Judge-estimated acceptability of $m_i$ on $x$ \\
$A(x)$       & The acceptable model set for $x$ \\
$c(m_i,x)$   & Realized generation cost of $m_i$ on $x$ \\
$\bar c_i$   & Mean generation cost of $m_i$ on the training partition \\
$m^*(x)$     & The minimal sufficient model (oracle policy) for $x$ \\
$\hat{m}(x)$ & The model selected by a router for $x$ \\
$\tau$       & Tolerated quality-violation rate (budget) \\
\bottomrule
\end{tabular}
}
\caption{Main notation.}
\label{tab:notation}
\end{table}

\subsection{Cost Function}
\label{app:cost}

The inference cost of $m_i$ on $x$ is
\begin{equation}
c(m_i,x) = p_i^{\text{in}}\,T_{\text{in}}(x)
         + p_i^{\text{out}}\,T_{\text{out}}(m_i,x) + b_i,
\end{equation}
where $p_i^{\text{in}},p_i^{\text{out}}$ are input/output token prices,
$T_{\text{in}}(x)$ is the input-token count, $T_{\text{out}}(m_i,x)$ the
output-token count, and $b_i$ an optional fixed per-call cost. The cost
function is a configurable deployment parameter: if prices change, labels
and results can be recomputed.

We separate the cost of \emph{evaluating} a router from the cost estimates
it \emph{uses to decide}. Evaluation charges the realized cost $c(m_i,x)$
of each recorded response. Routing decisions instead use only the
model-wise mean cost $\bar c_i$, averaged over the training partition of
the corresponding split, so no test-request cost enters a decision.

\subsection{Evaluation Metrics}

AIQ is the only operating-point-independent metric and is therefore the
one we use for fair comparison \emph{across} routers; the remaining
decision metrics---Cost-Optimal Rate, cost saving, violation, and
over-route---each characterize one deployment dimension and are read jointly,
none subordinate to another. Positive cost regret and selection entropy are
reported as per-router behavioral diagnostics in Appendix~\ref{app:results}
(Tables~\ref{tab:budgetfree} and~\ref{tab:tunable}).

\textbf{Cost-Optimal Rate.} The fraction of requests on which the router
selects exactly the minimal sufficient model---the minimal-cost acceptable
model:
\begin{equation}
\mathrm{CORate}=\frac{1}{|X|}\sum_{x\in X}\mathbb{I}[\hat{m}(x)=m^*(x)].
\end{equation}
This is a strict, cost-exact criterion: selecting an acceptable but
costlier model does \emph{not} count as a hit (it is a preserved-quality
over-route), and selecting a cheaper unacceptable model is a violation.
The Cost-Optimal Rate alone is therefore insufficient, and we read it
alongside the cost--quality metrics below.

\textbf{Cost saving} relative to Always Reference:
\begin{equation}
\mathrm{Saving}=1-\frac{\sum_{x\in X}c(\hat{m}(x),x)}{\sum_{x\in X}c(m_0,x)}.
\end{equation}

\textbf{Quality violation rate:}
\begin{equation}
\mathrm{Violation}=\frac{1}{|X|}\sum_{x\in X}\mathbb{I}[\hat{m}(x)\notin A(x)].
\end{equation}
In enterprise coding assistants, violations carry the steepest deployment
cost: routing to an unacceptable model can introduce functional errors,
debugging failures, or safety risks.

\textbf{Over-route rate.} An over-route selects an acceptable model that
is costlier than the minimal sufficient one. Writing
$\hat{c}=c(\hat{m}(x),x)$ and $c^*=c(m^*(x),x)$,
\begin{equation}
\mathrm{OverRoute}=\frac{1}{|X|}\sum_{x\in X}
\mathbb{I}\!\left[\hat{m}(x)\in A(x)\wedge \hat{c}>c^*\right].
\end{equation}
Over-routing does not harm quality but incurs unnecessary additional cost.

\textbf{Positive cost regret.} A naive regret can go negative when a
router picks an unacceptable but lower-cost model, masking violations. We
therefore report
\begin{equation}
\mathrm{Regret}_c^+=\frac{1}{\bar{c}_{\mathrm{ref}}}\cdot
\frac{1}{|X|}\sum_{x\in X}\max\!\left(0,\ \hat{c}-c^*\right),
\end{equation}
normalized by the Always-Reference per-request cost
$\bar{c}_{\mathrm{ref}}=\frac{1}{|X|}\sum_{x\in X}c_{\mathrm{ref}}(x)$ and
reported as a percentage; quality failures are captured separately by the
violation rate.

\textbf{Violation-controlled saving.} We also report the maximum saving
under a fixed violation budget, $\mathrm{Saving}@\mathrm{Violation}\le\tau$
(e.g., $\tau=5\%$ or $10\%$), answering: how much cost can be saved while
keeping the violation rate acceptable?

\subsection{Decision Rule and Willingness-to-Pay}
\label{app:wtp}

Every learned router except Avengers-Pro is trained only to predict
per-candidate acceptability $\hat{s}(m_i,x)\in[0,1]$, with cost entering
only at decision time through a willingness-to-pay (WTP) rule that
matches RouterBench:
\begin{equation}
\hat{m}(x) = \arg\max_{m_i\in M}\ \hat{s}(m_i,x)\cdot w - \bar c_i,
\end{equation}
where $w\ge0$ is the willingness to pay for one unit of predicted quality
and $\bar c_i$ is the mean of $c(m_i,x)$ over the training partition of the
corresponding split. As $w\!\to\!0$ the rule selects the lowest-estimated-cost model; as $w\!\to\!\infty$ the
predicted-quality term dominates and the rule selects the model with the
highest predicted acceptability, breaking ties toward lower cost. The
reference is a constant $\hat{s}\!\equiv\!1$ column, so it attains this
maximum by construction and is selected only when no cheaper candidate is
predicted equally acceptable. Sweeping $w$ over a fixed
grid traces a router's cost--quality frontier; the naive $\arg\max_i
\hat{s}$ rule (no cost term) is the $w\!\to\!\infty$ endpoint of this
sweep. Avengers-Pro is the sole exception: it folds cost into the routing
score through a fixed performance/cost mixing weight
(Appendix~\ref{app:impl}), exposing no WTP knob and being swept over that
weight instead.

This rule is the dual of the constrained objective in
Eq.~\eqref{eq:objective} of the main text. Replacing the realized cost by
its training-partition mean $\bar c_i$ and relaxing the per-request violation
indicator $\mathbb{I}[m_i\notin A(x)]$ by the predicted acceptability
$\hat{s}(m_i,x)$, the per-request Lagrangian is
$\bar c_i + \lambda\,(1-\hat{s}(m_i,x))$, whose minimizer over $m_i$
equals $\arg\max_{m_i}\hat{s}(m_i,x)\cdot\lambda - \bar c_i$. Thus
$w$ plays the role of the multiplier $\lambda$: larger $w$ tightens the
violation constraint, and the WTP sweep is a dual path over $\tau$.

\textbf{AIQ.} We summarize a router's cost--quality frontier by the normalized
area under its non-decreasing upper envelope, following the AIQ (Average
Improvement in Quality) of RouterBench~\citep{hu2024routerbench}. With
$\tilde{q}(x)$ the best quality attainable at normalized cost $\le x$,
\begin{equation}
\mathrm{AIQ} = \int_0^1 \tilde{q}(x)\,dx.
\end{equation}
Cost is normalized so that $x{=}0$ is the cheapest achievable total (the
per-request minimum summed over the test set) and $x{=}1$ the reference total.
This differs from RouterBench's axis in two ways, both deliberate.
\emph{(i)~Normalization:} RouterBench normalizes the area over the cost
range $[c_{\min},c_{\max}]$ set by the comparison set, so the scale shifts
with whichever routers are compared; we instead anchor to the fixed
[min-cost, reference] span, making AIQ comparable across router pools and
tables. \emph{(ii)~Envelope:} RouterBench
takes the non-decreasing \emph{convex} hull; we take the monotone upper
envelope (running maximum of quality over cost), with linear interpolation
between adjacent operating points. On our frontiers the two
coincide to within $0.002$, so the choice does not affect any reported result.

AIQ is operating-point-independent and is our primary cross-router metric. For
a tunable router we sweep willingness-to-pay to trace its full frontier and
integrate over it. Static and heuristic routers expose no such knob and
collapse to a single point; for them we build the envelope from that point
together with the cheapest and reference anchors. As a reference frontier we
include the single-model frontier---the non-decreasing envelope over
the individual models, i.e.\ the best cost--quality any single fixed model
attains without routing (the anchor named in Table~\ref{tab:main}). A router
earns its place only by exceeding this single-model AIQ.

\textbf{Operating point for scalar metrics.} A tunable router has no single
saving/violation value; we report its scalar metrics at the WTP point where
the violation rate equals the budget $\tau$. Because the grid is discrete,
we linearly interpolate between the two bracketing WTP points, which
corresponds to a randomized router (a standard construction in ROC and
cost-sensitive analysis). All routers are thus compared at the identical
quality bar (violation $=\tau$), removing the unfairness of each router
landing on a different violation level.

\textbf{Selection entropy.} As a behavioral diagnostic we report the
normalized Shannon entropy of a router's model-choice distribution over the
test set, $\mathrm{SelEntr}=-\sum_{i} p_i\log p_i / \log M$, where $p_i$ is
the fraction of requests routed to model $i$ and $M$ is the pool size.
$\mathrm{SelEntr}=0$ means the router always picks one model; $1$ means it
spreads choices uniformly. Entropy has no preferred direction---it describes
selection diversity, not quality. Both diagnostics are reported per router
in Appendix~\ref{app:results} (Tables~\ref{tab:budgetfree}
and~\ref{tab:tunable}).

\section{Data Construction, Anonymization, and Excluded Samples}
\label{app:data}

\subsection{Anonymization and Quality Checks}

All raw requests are LLM-assisted rewritten before entering the
benchmark. The rewriter removes or replaces user identities, project
names, internal service names, credentials, file paths, domains, database
fields, business entities, and any other identifying information, while
preserving coding-task intent, context structure, error patterns, and
engineering constraints. Three checks follow: whether the sample still
contains internal identifiers; whether the rewritten request preserves
the original task semantics; and whether it still has a clear
code-related goal. Samples that cannot be safely anonymized, are
semantically distorted, have an unclear task, or have severely
insufficient context are removed. The public release contains no raw
requests, anonymization mappings, or internal audit records.

\subsection{Invalid and Ambiguous Cases}

A request--response instance is excluded from automatic label
construction if any of the following holds:
\begin{enumerate}
\item the request is empty, malformed, non-code-related, or fails
safety/privacy filtering;
\item the reference model fails to generate a usable response;
\item the candidate response is empty, malformed, or from a failed call;
\item the judge output cannot be parsed into the required schema;
\item the judge output cannot be mapped back to the hidden
reference/candidate identities;
\item the request contains residual private information after
anonymization;
\item the request is too ambiguous for either automatic judging or human
audit to determine reference-quality sufficiency.
\end{enumerate}
Excluded samples are kept only for audit statistics and are not used to
train or evaluate routers.

\section{Automatic Category and Rubric Annotation}
\label{app:annotation}

This appendix specifies the three-stage metadata annotation pipeline
summarized in Section~\ref{sec:annotation}. The pipeline produces
interpretable metadata --- a coarse taxonomy with a category-level rubric
per category, a normalized capability-tag set, and per-request category
assignments. It is \emph{not} a ground-truth classifier: the routing
supervision signal remains the minimal sufficient model label
(Section~\ref{sec:mslabel}), decided downstream from judge outputs and
model costs. The metadata anchors rubric-aware judging, supports category- and
capability-wise analysis, and provides the structured features for the
Metadata router (Appendix~\ref{app:impl}).

\subsection{Pipeline Overview}

The pipeline runs a single LLM over three independently
resumable stages. Category discovery uses only a seeded random sample;
realignment runs over the full dataset. Table~\ref{tab:stages}
summarizes each stage's input and output.

\begin{enumerate}
\item \textbf{Facet extraction.} For each sampled request, the LLM
extracts a structured facet record instead of a single task-type phrase:
primary intent, requested action, software artifact, language/stack,
context type, expected output type, required capabilities, risk factors,
and ordinal complexity/ambiguity. Structured facets ground discovery in
what the request actually asks for.
\item \textbf{Taxonomy, rubric, and capability discovery.} Facets are
aggregated into a compact frequency summary from which the LLM
induces a coarse taxonomy of 10--14 categories and a normalized,
deduplicated capability-tag set. Discovery is seeded with a preferred
category list but may adapt it. A naming/stability validator enforces
PascalCase names, forbids \texttt{General*} prefixes and unrecognized
\texttt{And}-combinations, flags near-duplicate names, and bounds
category count and size. A sentinel \texttt{OtherOrAmbiguous} category is
always guaranteed so hard-to-classify requests are never force-fitted.
Each category is also given a \emph{category-level rubric} (a small set
of checkable dimensions naming the quality aspects a judge should verify
for that task type); these rubrics are the judging standard
(Appendix~\ref{app:judge}) and are derived from the requests and their category
metadata only, without the reference or candidate responses.
\item \textbf{Full-dataset realignment.} Every request is assigned to the
fixed taxonomy: one primary category, zero or more secondary categories,
capability tags, complexity, ambiguity, a confidence in $[0,1]$, and an
\texttt{is\_mixed\_task} flag. Off-taxonomy primaries are fuzzily snapped
to the nearest valid name above a similarity threshold, else set to
\texttt{OtherOrAmbiguous} with reduced confidence; off-vocabulary
capability tags are snapped or dropped; secondary categories are filtered
and de-duplicated against the primary. A validation report aggregates the
category, capability, complexity, and ambiguity distributions and flags
quality issues (very small/large categories, a zero
\texttt{OtherOrAmbiguous} rate, an excessive low-confidence rate,
near-duplicate capability tags), recommending low-confidence and
mixed-task samples for manual review.
\end{enumerate}

\begin{table*}[t]
\centering
{\small
\begin{tabular}{@{}lp{3.1cm}p{5.2cm}p{6.2cm}@{}}
\toprule
Stage & Name & Input & Output \\
\midrule
1 & Facet extraction & sampled request text & per-request intent, action, artifact, stack, context type, expected output, required capabilities, risk factors, complexity, ambiguity \\
2 & Taxonomy, rubric \& capability discovery & aggregated facet summary & 10--14 PascalCase stable categories (incl.\ \texttt{OtherOrAmbiguous} fallback), each with a category-level rubric; + a normalized, deduplicated capability-tag set \\
3 & Full-dataset realignment & fixed taxonomy + all requests & per-request primary/secondary categories, capability tags, complexity, ambiguity, confidence, \texttt{is\_mixed\_task} \\
\bottomrule
\end{tabular}
}
\caption{The three stages of automatic metadata annotation.}
\label{tab:stages}
\end{table*}

For reproducibility, sampling is seeded and independent of input
ordering.

\subsection{Metadata and Rubric Annotation}

Algorithm~\ref{alg:annotate} gives the full annotation procedure
corresponding to the three stages of Table~\ref{tab:stages}.

\begin{algorithm}[t]
\caption{\textbf{Metadata and rubric annotation}}
\label{alg:annotate}
\textbf{Input}: requests $X$; annotation LLM $M$; sample limit, batch size, seed\\
\textbf{Output}: taxonomy $T$ (with per-category rubrics), capability set $P$, assignments $A$
\begin{algorithmic}[1]
\STATE \COMMENT{Stage 1: facet extraction on a seeded sample}
\STATE $S \gets \textsc{SeededSample}(X)$;\quad $F \gets \emptyset$
\FOR{each batch $B$ in $\textsc{Batches}(S)$}
  \STATE $F \gets F \cup M.\textsc{ExtractFacets}(B)$
\ENDFOR
\STATE \COMMENT{Stage 2: taxonomy, rubric, capability discovery}
\STATE $\mathit{sum} \gets \textsc{AggregateFacets}(F)$
\STATE $T \gets M.\textsc{DiscoverCategories}(\mathit{sum})$
\IF{$\textsc{ParseFailed}(T)$}
  \STATE $T \gets \textsc{PreferredCategories}$
\ENDIF
\STATE ensure \texttt{OtherOrAmbiguous} $\in T$
\STATE $T \gets \textsc{ValidateAndWarn}(T)$
\STATE $P \gets \textsc{NormalizeDedup}(M.\textsc{DiscoverCaps}(F, T))$
\STATE \COMMENT{Stage 3: full-dataset realignment (fixed $T$)}
\STATE $A \gets \emptyset$
\FOR{each batch $B$ in $\textsc{Batches}(X)$}
  \STATE $\mathit{raw} \gets M.\textsc{Align}(B, T, P)$
  \FOR{each request $x$ in $B$}
    \STATE $A[x] \gets \textsc{CleanAssign}(\mathit{raw}[x], T, P)$
  \ENDFOR
\ENDFOR
\STATE $\textsc{BuildValidationReport}(A, T, P)$
\RETURN $T, P, A$
\end{algorithmic}
\end{algorithm}

\subsection{Minimal Sufficient Model Labeling}

Given the multi-model responses (Section~\ref{sec:responses}) and the
acceptability judgments (Section~\ref{sec:judging}), the minimal
sufficient model label of Section~\ref{sec:mslabel} is computed by a pure
recomputation with no additional model calls
(Algorithm~\ref{alg:label}), so it can be re-run under any cost table.

\begin{algorithm}[htbp]
\caption{\textbf{Minimal sufficient model labeling}}
\label{alg:label}
\textbf{Input}: per-model responses $Y$; judgments $V$; cost $c$; reference $m_0$; anomaly set $\Omega$\\
\textbf{Output}: minimal sufficient model label $m^*(x)$ and cost fields
\begin{algorithmic}[1]
\IF{$x \in \Omega$ \OR any verdict in $V[x]$ failed to parse}
  \RETURN $\textsc{Anomaly}(x)$
\ENDIF
\STATE $\mathit{Acc} \gets \{\, m_i : V[x][m_i]\text{ acceptable} \,\}$
\IF{$Y[x][m_0]$ is usable}
  \STATE $\mathit{Acc} \gets \mathit{Acc} \cup \{m_0\}$
\ENDIF
\IF{$\mathit{Acc} = \emptyset$}
  \RETURN $\textsc{Anomaly}(x)$
\ENDIF
\STATE $m^* \gets \arg\min_{m \in \mathit{Acc}} c(m, x)$ \COMMENT{ties: fixed order}
\STATE $b \gets \max_{m} c(m, x)$;\quad $s \gets 1 - c(m^*, x)/b$
\RETURN $(m^*,\ \mathit{Acc},\ c(m^*,x),\ b,\ s)$
\end{algorithmic}
\end{algorithm}

Because $m_0$ enters $\mathit{Acc}$ and $m^*$ minimizes \emph{realized}
cost, a request can have an acceptable low-cost candidate yet still take
$m^*=m_0$ when that candidate's longer output makes it costlier than the
reference; this accounts for the small gap between the $11.0\%$ reference
share and the $10.8\%$ served by the reference alone
(Section~\ref{sec:results}).

The acceptability verdict for each candidate is produced by the
pairwise judge (Section~\ref{sec:judging}): the judge is
asked whether the anonymized candidate response is independently usable
relative to the reference along the rubric dimensions, with the reference
placed in a randomly chosen slot.

\subsection{Annotation Prompt Structure}

Each prompt pairs a system prompt fixing the role with a user prompt that
carries the data under a strict JSON output contract; all outputs are
parsed by a tolerant extractor that coerces malformed responses into safe
defaults instead of failing. We summarize the four prompts below---stage~2
issues two, for taxonomy/rubric discovery and capability
normalization---with the verbatim templates (carrying a
\texttt{PROMPT\_VERSION} stamp) released with the code and data.

\begin{itemize}
  \item \textbf{Facet extraction.} The system prompt casts the model as an
  analyst that describes \emph{what} is asked, never inventing details. The
  user prompt requests, per request, a JSON object with primary intent,
  requested action, software artifact, language/stack, context type,
  expected output type, required-capability tags, risk factors, and ordinal
  complexity/ambiguity.
  \item \textbf{Taxonomy and rubric discovery.} Given an aggregated facet
  summary, the model designs 10--14 PascalCase categories (no
  \texttt{General*} names, no ad-hoc \texttt{And}-combinations, always
  including \texttt{OtherOrAmbiguous}), seeded with a preferred set. Each
  category returns a definition, include/exclude cues, common capabilities,
  and its category-level rubric --- a set of task-specific, checkable
  dimensions (name + criterion), instructed to avoid purely generic
  dimensions such as ``correctness''/``clarity''/``completeness.''
  \item \textbf{Capability normalization.} Given the raw capability tags
  with frequencies, the model returns one deduplicated snake\_case
  vocabulary, merging synonyms into canonical tags.
  \item \textbf{Realignment.} Given the fixed taxonomy and capability set,
  the model assigns each request exactly one primary category, optional
  secondary categories, capability tags, complexity, ambiguity, a
  confidence in $[0,1]$, and an \texttt{is\_mixed\_task} flag, using
  \texttt{OtherOrAmbiguous} rather than force-fitting.
  \end{itemize}

\section{Discovered Taxonomy and Category Statistics}
\label{app:taxonomy}

This appendix reports the coarse taxonomy discovered by the annotation
pipeline (Appendix~\ref{app:annotation}) on the 2{,}000 CodeRouteBench
requests. The taxonomy has 14 categories, including the
\emph{Other / Ambiguous} fallback (Table~\ref{tab:taxonomy}). Category names in the code artifacts
use PascalCase (e.g., \texttt{ProgramComprehension}); the paper displays
the readable form (e.g., Code Comprehension).

\begin{table}[htbp]
\centering
{\small
\begin{tabular}{@{}lrr@{}}
\toprule
Category & \#Req. & Share \\
\midrule
Code Generation           & 367 & 18.4\% \\
Code Comprehension        & 312 & 15.6\% \\
Bug Fixing                & 275 & 13.8\% \\
DevOps \& CI/CD           & 208 & 10.4\% \\
Documentation             & 156 & \phantom{0}7.8\% \\
Runtime Diagnosis         & 150 & \phantom{0}7.5\% \\
Data \& Query Processing  & \phantom{0}91 & \phantom{0}4.5\% \\
Environment \& Dependencies & \phantom{0}89 & \phantom{0}4.5\% \\
Test Engineering          & \phantom{0}87 & \phantom{0}4.3\% \\
Refactoring               & \phantom{0}85 & \phantom{0}4.2\% \\
System Design             & \phantom{0}80 & \phantom{0}4.0\% \\
Security \& Compliance    & \phantom{0}50 & \phantom{0}2.5\% \\
Migration \& Compatibility & \phantom{0}37 & \phantom{0}1.9\% \\
Other / Ambiguous         & \phantom{0}13 & \phantom{0}0.7\% \\
\midrule
Total                     & 2000 & 100\% \\
\bottomrule
\end{tabular}
}
\caption{Discovered taxonomy: category, number of requests, and share of
the 2{,}000-request dataset. Categories are ordered by frequency.}
\label{tab:taxonomy}
\end{table}

The low \emph{Other / Ambiguous} share (0.7\%) indicates that the
taxonomy covers the request distribution well, with few requests left
unclassified. The head of the distribution --- comprehension, generation,
and bug fixing --- reflects a real enterprise AI-coding workload rather
than the function-completion-heavy profile of hand-crafted coding
benchmarks.

\subsection{Category Definitions}

\begin{description}
\item[Code Comprehension] Explaining, classifying, inspecting, reviewing,
or reasoning about existing code or configuration without primarily
changing it. Includes code reviews, behavior explanations, static
analysis, and diff summarization.
\item[Code Generation] Creating new source code, scripts, commands,
components, middleware, or functions from requirements. The main
deliverable is an implementation rather than review, diagnosis, or
design.
\item[Bug Fixing] Identifying and correcting defects in code,
configuration, tests, or scripts where incorrect behavior is already
observed or implied. The deliverable is a fix, patch, or corrected code.
\item[Runtime Diagnosis] Investigating observed runtime behavior, logs,
failures, connectivity issues, or state inconsistencies without
necessarily requiring a code patch. Includes explaining symptoms,
narrowing root causes, and recommending diagnostic steps.
\item[Environment \& Dependencies] Language runtimes, package
dependencies, import paths, build environments, local setup, or
compatibility warnings needed for code to run --- environment-specific
issues that are not primarily deployment pipelines.
\item[DevOps \& CI/CD] Deployment, containers, infrastructure
configuration, release workflows, Git operations, CI/CD, or
cloud/Kubernetes resources --- commands and configuration for operational
delivery.
\item[Data \& Query Processing] Querying, transforming, aggregating,
validating, or persisting data in databases, files, streams, or
structured formats. Includes SQL, ORM logic, data-consistency analysis,
and reporting scripts.
\item[Test Engineering] Creating, modifying, diagnosing, or planning
tests, suites, fixtures, mocks, or test infrastructure, across unit,
integration, API, asynchronous, and regression testing.
\item[Refactoring] Reorganizing, simplifying, deduplicating, or improving
maintainability of existing code while preserving behavior --- extracting
functions, reducing duplication, improving naming, restructuring logic.
\item[System Design] Designing or restructuring the high-level
organization, interfaces, workflows, or integration patterns of a
system. Includes planning APIs, module boundaries, and data flows beyond
implementation details.
\item[Security \& Compliance] Security-sensitive code, authentication,
authorization, detection rules, secrets, vulnerabilities, abuse
prevention, or compliance-oriented review.
\item[Migration \& Compatibility] Adapting code or configuration across
versions, frameworks, APIs, languages, or platforms, including
deprecation handling and backward-compatibility constraints.
\item[Documentation] Writing, editing, summarizing, or improving
technical prose, Markdown documentation, changelogs, reports, or
user-facing communication --- the deliverable is text rather than
executable code.
\item[Other / Ambiguous] Requests that do not clearly fit any category or
lack enough information to determine a dominant task type.
\end{description}

\subsection{Capability Tags}

The annotation pipeline also induces a normalized, deduplicated
capability vocabulary of 73 snake\_case tags, assigned to requests
independently of the primary category (a request carries zero or more
tags). Tags span programming languages (e.g., \texttt{python\_programming},
\texttt{go\_programming}, \texttt{typescript\_programming}), reasoning
skills (e.g., \texttt{root\_cause\_analysis},
\texttt{edge\_case\_reasoning}, \texttt{concurrency\_reasoning}),
and engineering activities (e.g., \texttt{containerization},
\texttt{test\_automation}, \texttt{schema\_design}). Table~\ref{tab:caps}
lists the 20 most frequent tags; the full vocabulary ships with the
release.

\begin{table*}[t]
\centering
{\small
\begin{tabular}{@{}lr@{\hspace{3em}}lr@{}}
\toprule
Tag & \# & Tag & \# \\
\midrule
\texttt{python\_programming}     & 479 & \texttt{backend\_development}      & 255 \\
\texttt{configuration\_reasoning}& 463 & \texttt{database\_reasoning}       & 250 \\
\texttt{error\_handling}         & 403 & \texttt{go\_programming}           & 242 \\
\texttt{code\_generation}        & 387 & \texttt{runtime\_error\_diagnosis} & 240 \\
\texttt{command\_line\_usage}    & 379 & \texttt{containerization}         & 230 \\
\texttt{code\_review}            & 304 & \texttt{architecture\_reasoning}   & 228 \\
\texttt{program\_comprehension}  & 300 & \texttt{file\_system\_operations}  & 226 \\
\texttt{technical\_communication}& 299 & \texttt{api\_contract\_reasoning}  & 221 \\
\texttt{validation\_logic}       & 289 & \texttt{api\_usage}                & 219 \\
\texttt{root\_cause\_analysis}   & 269 & \texttt{frontend\_development}     & 208 \\
\bottomrule
\end{tabular}
}
\caption{The 20 most frequent capability tags (of 73), with the number of
requests carrying each.}
\label{tab:caps}
\end{table*}
\subsection{Category Rubric Examples}

Each category carries a rubric of task-specific, checkable dimensions
that the judge applies to every request of that category. Two examples:

\paragraph{Bug Fixing.}
\begin{itemize}
\item root cause is correctly identified;
\item fix is minimal and preserves intended behavior;
\item edge cases and error paths are handled;
\item patch matches the language and project conventions.
\end{itemize}

\paragraph{Security \& Compliance.}
\begin{itemize}
\item security properties and trust boundaries are explicit;
\item common attack paths are considered;
\item secret handling and error responses are safe;
\item recommendations are practical and not security theater.
\end{itemize}

\section{Substitutability Judging Protocol}
\label{app:judge}

\subsection{Judge Input, Output, and Protocol}

For each candidate response, the judge receives the request text, the
category-level rubric dimensions of the request's category
(Appendix~\ref{app:annotation}), and an
anonymized pair of the reference and candidate responses. It decides not
which response is ``better,'' but whether the candidate
is independently usable at the reference's quality level for the same
task. The structured verdict is
summarized in Table~\ref{tab:judgeout}.

\begin{table}[htbp]
\centering
{\small
\begin{tabular}{@{}p{2.2cm}p{4.7cm}@{}}
\toprule
Field & Meaning \\
\midrule
\texttt{acceptable} & \texttt{true}/\texttt{false}: candidate reaches reference quality \\
\texttt{quality\_gap} & \texttt{none} / \texttt{small} / \texttt{large}: severity of the shortfall \\
\texttt{dimensions} & per rubric dimension: sufficient, insufficient, or not-applicable \\
\texttt{reason} & short justification (for audit) \\
\bottomrule
\end{tabular}
}
\caption{Judge output schema (substitutability judging).}
\label{tab:judgeout}
\end{table}

Each candidate is judged once, with the reference placed in a randomly
chosen slot ($\approx$50/50 across the dataset) so that neither slot
systematically holds the reference, and the judge is not told which slot
is which. The \texttt{acceptable} field is exactly the candidate
acceptability label $a_i(x)$ of Section~\ref{sec:refquality}, consumed by
Algorithm~\ref{alg:label}. If the verdict fails to parse, the pair is
marked \texttt{parse\_failed} and routed to the invalid set
(Appendix~\ref{app:data}).

\subsection{Judge Prompt Structure}

We summarize the judge prompt rather than reproduce it in full; the
verbatim templates are released with the code and data. The system
prompt casts the judge as an evaluator that decides whether a
\emph{target} response is \emph{independently usable} for the user's
task, explicitly \emph{without} inferring model identity, strength, or
source from the response label or writing style. The user prompt
provides: the original request; the request's category and rubric
dimensions (Appendix~\ref{app:annotation}); the two anonymized responses
(A and B) with the target one named; and instructions to (i) judge only
the target, (ii) treat the A/B positions as arbitrary, and
(iii) decide usability rather than which response is ``better.''

The prompt enumerates explicit acceptance and rejection criteria. A
target is acceptable if it correctly addresses the main request, gives
enough actionable information, satisfies the task-relevant dimensions,
and has no critical factual, reasoning, code, safety, or
instruction-following error. It is unacceptable if it fails the core
request, gives code/commands/guidance that would not work, omits required
information, contains a serious hallucination or unsafe instruction, or
is too vague to act on. The prompt further instructs the judge \emph{not}
to penalize a target merely for being shorter, less polished, or
stylistically different while still completing the task, and gives a
specific rule for implementation/configuration tasks: a central API,
config field, CLI flag, or setting that is likely nonexistent or
unrunnable marks that dimension insufficient and the response
unacceptable, whereas a replaceable example or placeholder keeps it
acceptable with a small quality gap. The judge returns the structured
verdict of Table~\ref{tab:judgeout}.
\section{Implementation Details}
\label{app:impl}

\subsection{Model Pool and Pricing}

\textbf{Model pool.} Five candidate models---DeepSeek V4-Flash, DeepSeek
V4-Pro, Qwen3-Coder, Kimi K2.5, and GLM 5.1, in ascending order
of mean per-request cost---and one reference
model, Claude Opus 4.8. Per-token input/output
prices are listed in Table~\ref{tab:prices}; there is no fixed per-call
cost. Per-request costs are recomputed from logged token counts. The judge
that produces the acceptability labels, and the LLM driving the
automatic category, rubric, and metadata annotation
(Appendix~\ref{app:annotation}), is GPT-5.5---held separate from the routed
pool, so no candidate ever evaluates its own response.

\begin{table}[!t]
\centering
{\small
\begin{tabular}{@{}lcc@{}}
\toprule
Model & Input & Output \\
\midrule
DeepSeek V4-Flash        & 0.09  & 0.18  \\
DeepSeek V4-Pro          & 0.435 & 0.87  \\
Qwen3-Coder              & 0.22  & 1.80  \\
Kimi K2.5                & 0.375 & 2.025 \\
GLM 5.1                  & 0.966 & 3.036 \\
Claude Opus 4.8 (ref.)   & 5.00  & 25.00 \\
\bottomrule
\end{tabular}
}
\caption{Model pool and published token prices (USD per 1M tokens).}
\label{tab:prices}
\end{table}

\subsection{Response Collection and Splits}

\textbf{Response collection.} All six models answer each request under one
shared system prompt and a single fixed generation configuration; the
verbatim prompt and configuration are released with the code and data.

\textbf{Splits and variance.} Each result is the mean\,$\pm$\,standard
deviation over five independent 70/30 train/test splits, each stratified by
request category and drawn with a fixed seed (137, 419, 727, 1013, 2029).
Hyperparameters are each method's
published defaults; no validation set is held out.

\subsection{Information Visibility}

\textbf{Information visibility.} Table~\ref{tab:visibility} summarizes what
is accessible at each stage: benchmark construction sees everything, but a
front-end router at test time sees only the request text (and the
text-derived structured metadata), never candidate outputs, judge signals,
or labels.

\begin{table}[!t]
\centering
{\small
\begin{tabular}{@{}p{3.7cm}ccc@{}}
\toprule
Information & Constr. & Train & Test \\
\midrule
Request text            & Yes & Yes & Yes \\
Structured metadata\textsuperscript{\dag} & Yes & Yes & Yes \\
Reference response      & Yes & No  & No  \\
Candidate responses     & Yes & No  & No  \\
Category-level rubric    & Yes & No  & No \\
Judge outputs           & Yes & No  & No  \\
Acceptability labels    & Yes & No  & No  \\
Min.\ sufficient label  & Yes & Yes & No  \\
Acceptable model set    & Yes & No  & No  \\
Model cost table        & Yes & Yes & Yes \\
\bottomrule
\end{tabular}

{\small \textsuperscript{\dag} Optional Metadata-router input, derived from the
request text by the phase-1 classifier (Appendix~\ref{app:annotation}); as a
function of the request text it is reproducible at test time with no label
leakage.\par}
}
\caption{Information available at each stage. Constr.: benchmark
construction; Train: router training; Test: router testing.}
\label{tab:visibility}
\end{table}

\subsection{Routers and Decision Layer}

\textbf{Embeddings.} Front-end routers use \texttt{all-MiniLM-L6-v2}
(384-d)~\citep{wang2020minilm} sentence embeddings of the request text;
EmbedLLM-MF keeps the original matrix-factorization design but encodes
prompts with \texttt{e5-base-v2} (768-d)~\citep{wang2022e5} in place of the
GTE-Qwen2-7B encoder (3584-d) used in the LLMRouterBench implementation.

\textbf{Feature-extraction accounting.} Reported routing costs cover only
downstream model invocations. The precomputed cost and latency of either feature
extractor---request embedding or metadata annotation---are excluded, because this
experiment compares their routing signal rather than end-to-end serving economics.

\textbf{Router hyperparameters (defaults).} Embedding-kNN: $k=10$, cosine.
Embedding-Ridge: $\alpha=1.0$. Metadata: per-candidate Ridge ($\alpha=1.0$),
identical to Embedding-Ridge but with one-hot structured metadata features
(self-contained flag, complexity, and task category; derived from the
request text in phase~1) in place of
the neural embedding. Embedding-MLP: two hidden layers of 100,
early stopping. C-RoBERTa cluster:
$K=3$ K-means. Avengers-Pro: $K=32$ clusters, top-$k=1$, $\beta=9.0$,
performance/cost weights $0.7/0.3$. EmbedLLM-MF: embedding dim 1024, noise
$\alpha=0.05$, 512 epochs, learning rate $10^{-4}$, Adam with weight decay
$10^{-5}$; a per-class inverse-frequency weighting is added to the
cross-entropy because acceptability is class-imbalanced on this dataset.

\textbf{Decision layer.} The willingness-to-pay grid is 22 points spanning
$[10^{-3},10^{4}]$, densest in the elbow region $[0.05,10]$ where the
trade-off is resolved. Scalar metrics are reported at the interpolated
operating point with violation rate $\tau$ (Appendix~\ref{app:wtp}); the main table uses
$\tau=10\%$ and we additionally report $\tau=5\%$. Cascading is billed for
every model tried in cost-ascending order up to and including the first
acceptable one. Avengers-Pro has no willingness-to-pay parameter; we trace its
frontier by sweeping the (performance, cost) mixing weight (performance
$1-\alpha$, cost $\alpha$) over $\alpha\in[0,1]$ on the same normalized plane,
then read its scalar metrics at $\tau$ and its AIQ from that swept frontier as
for every other tunable router.

\subsection{Computing Infrastructure}
\label{app:infra}

All routing experiments run on CPU; no GPU is required. Candidate and
reference responses are collected through provider inference APIs, and
request embeddings
(\texttt{all-MiniLM-L6-v2}, \texttt{e5-base-v2}) are precomputed once and
cached, so no transformer inference runs during routing. The routers are
lightweight scikit-learn learners plus a small PyTorch matrix-factorization
model (EmbedLLM-MF), trained on CPU in minutes and fitting comfortably in a
few GB of RAM. Experiments were run on an Intel Xeon Platinum 8468V server
under Ubuntu~24.04.4 LTS, using Python~3.12.3, numpy~2.5.1, scipy~1.18.0,
scikit-learn~1.9.0, sentence-transformers~5.6.0, and PyTorch~2.13.0.

\section{Complete Results and Analysis}
\label{app:results}

\subsection{Full Metrics at Both Budgets}
\label{app:full-metrics}

Table~\ref{tab:budgetfree} reports static baselines and heuristic routers at
their intrinsic operating points, alongside the single-model frontier and
zero-violation Oracle bounds. Table~\ref{tab:tunable} covers the tunable learned routers at both
budgets, $\tau{=}10\%$ and $\tau{=}5\%$. Tightening the budget reduces
Metadata's saving from $46.09\%$ to $28.06\%$ and pushes more requests
back to the reference model: over-route rate and positive cost regret rise,
and selection entropy falls as choices concentrate on fewer models.
Fixed-budget router values are interpolated from the two bracketing
test-sweep points, not measured at a validated deployment threshold. At
$0\%$, $5\%$, and $10\%$ violation budgets the full-information Oracle saves
$82.24\%$, $93.39\%$, and $96.99\%$, respectively. No test-request cost is
used for a front-end decision. AIQ is
operating-point-independent and reported once per method.

\begin{table*}[!t]
\centering
{\small
\setlength{\tabcolsep}{4pt}
\begin{tabular}{@{}lccccccc@{}}
\toprule
 & CO Rate $\uparrow$ & Saving $\uparrow$ & Viol.\ $\downarrow$ & Over $\downarrow$ & Reg$^+$ $\downarrow$ & SelEntr & AIQ $\uparrow$ \\
\midrule
\multicolumn{8}{@{}l}{\emph{Reference upper bounds (zero violations)}} \\
Oracle                 & 1.00 & .82 & .00 & .00 & \phantom{0}0.0 & .63 & \textbf{.972}\std{.004} \\
Oracle-cascade         & .96 & .74 & .00 & .33 & \phantom{0}8.0 & .61 & .958\std{.006} \\
\midrule
\multicolumn{8}{@{}l}{\emph{Static baselines (intrinsic operating point)}} \\
Always Reference       & .11 & .00 & .00 & .89 & 82.2 & .00 & .836\std{.009} \\
Always Min-Cost        & .67 & .99 & .33 & .00 & \phantom{0}0.0 & .00 & .836\std{.009} \\
Random                 & .17 & .78 & .27 & .56 & 17.1 & 1.00 & .829\std{.009} \\
\midrule
\multicolumn{8}{@{}l}{\emph{Router-free anchor}} \\
Single-model frontier & --- & --- & --- & --- & --- & --- & .854\std{.008} \\
\midrule
\multicolumn{8}{@{}l}{\emph{Heuristic routers (intrinsic operating point)}} \\
Length-based           & .24 & .94 & .33 & .43 & \phantom{0}3.5 & .86 & .827\std{.010} \\
Keyword                & .28 & .93 & .30 & .42 & \phantom{0}4.2 & .76 & .839\std{.014} \\
\bottomrule
\end{tabular}
}
\caption{Static baselines, heuristic routers, the single-model frontier, and
zero-violation Oracle bounds (means over five stratified splits; sample
standard deviations shown for AIQ). Reg$^+$ is positive cost regret as a
percentage of mean reference cost; SelEntr is normalized selection entropy
(Appendix~\ref{app:formal}).}
\label{tab:budgetfree}
\end{table*}

\begin{table*}[!t]
\centering
{\small
\setlength{\tabcolsep}{4pt}
\begin{tabular}{@{}l cccccc cccccc c@{}}
\toprule
& \multicolumn{6}{c}{$\tau{=}10\%$} & \multicolumn{6}{c}{$\tau{=}5\%$} & \\
\cmidrule(lr){2-7}\cmidrule(lr){8-13}
 & CO & Save & Viol & Over & Reg$^+$ & SelE & CO & Save & Viol & Over & Reg$^+$ & SelE & AIQ $\uparrow$ \\
\midrule
Metadata (Ridge)   & .17 & .46 & .10 & .73 & 38.7 & .79 & .14 & .28 & .05 & .81 & 55.7 & .64 & \textbf{.878}\std{.003} \\
Embedding (MLP)    & .15 & .38 & .10 & .75 & 47.6 & .71 & .13 & .22 & .05 & .82 & 61.7 & .55 & .857\std{.011} \\
Embedding (kNN)    & .19 & .41 & .10 & .71 & 45.9 & .80 & .17 & .23 & .05 & .78 & 61.7 & .57 & .859\std{.009} \\
Embedding (Ridge)  & .17 & .38 & .10 & .73 & 47.1 & .80 & .15 & .22 & .05 & .80 & 61.9 & .60 & .856\std{.007} \\
Embedding (GBDT)   & .15 & .44 & .10 & .75 & 42.2 & .78 & .13 & .24 & .05 & .82 & 59.7 & .57 & .866\std{.010} \\
C-RoBERTa cluster  & .10 & .38 & .10 & .80 & 49.3 & .34 & .11 & .20 & .05 & .84 & 64.2 & .23 & .860\std{.006} \\
EmbedLLM-MF        & .42 & .37 & .10 & .48 & 48.9 & .40 & .30 & .21 & .05 & .65 & 62.1 & .39 & .849\std{.010} \\
Avengers-Pro$^{\dagger}$ & .12 & .35 & .10 & .78 & 52.0 & .66 & .12 & .19 & .05 & .83 & 65.1 & .44 & [.851]\std{.007} \\
\bottomrule
\end{tabular}

{\small \textsuperscript{\dag} Avengers-Pro sweeps a mixing weight rather than a
willingness-to-pay knob, so its AIQ (bracketed) is not strictly comparable.}
}
\caption{Tunable learned routers at both violation budgets (means over five
stratified splits; sample standard deviations shown for AIQ).
Decision metrics are interpolated on each
router's test frontier at violation budget $\tau$, so Violation equals $\tau$
by construction. AIQ is reported once per router. Reg$^+$ and SelEntr as in
Table~\ref{tab:budgetfree}. Saving and Violation at $\tau{=}10\%$
correspond to the learned-router results in Table~\ref{tab:main} of the main paper.}
\label{tab:tunable}
\end{table*}

\subsection{Per-Category Routing Decisions}
\label{app:percat}

\begin{figure*}[p]
\centering
\includegraphics[width=\textwidth]{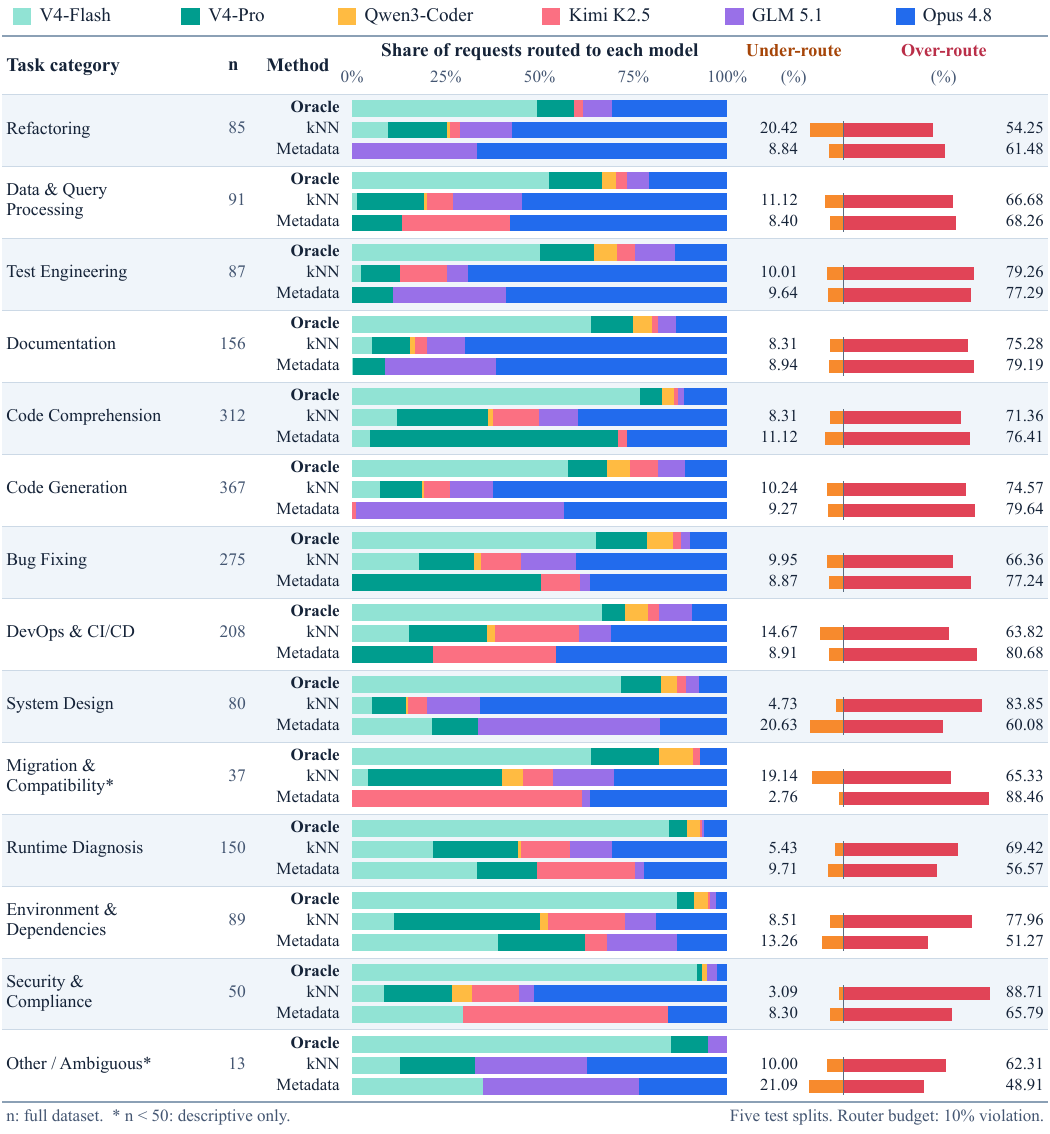}
\caption{Per-category routing decisions. Stacked bars show the model
shares for the minimum-cost acceptable choice (Oracle), kNN, and Metadata
(Ridge). All three use the same five stratified test splits. We interpolate
each router at $\tau{=}10\%$ within each split, then average across splits.
Rows are sorted by decreasing Oracle reference share. The sample size $n$
counts requests in the full dataset; starred categories ($n<50$) are
descriptive only. Of all requests in each category, \emph{under-route}
(orange) is the percentage sent to an unacceptable model, and
\emph{over-route} (red) is the percentage sent to an acceptable model
that costs more than the Oracle choice for the same request.}
\label{fig:route-vs-oracle}
\end{figure*}

Beyond the aggregate metrics, we examine where each router's selections
diverge from the Oracle, category by category
(Figure~\ref{fig:route-vs-oracle}),
and how saving and violation stratify by category and complexity
(Figure~\ref{fig:strat-heatmap}). Unlike the full-dataset distributions in
Figure~\ref{fig:heatmap} of the main paper, these results are averaged over
five test splits. Category-level savings pool to the
headline value under reference-cost weights, whereas category violation
rates pool under request counts.

Across the five test splits, the Oracle selects the cheapest model for
$92.00\%$ of security and compliance requests, $86.67\%$ of dependency and
environment requests, and $84.44\%$ of runtime diagnostics requests. The
reference model accounts for the largest Oracle shares in refactoring
($30.77\%$), data and query processing ($20.74\%$), and test engineering
($13.85\%$). For refactoring, Metadata under-routes less often than kNN
($8.84\%$ vs.\ $20.42\%$) but over-routes more often ($61.48\%$ vs.\
$54.25\%$).

\subsection{Stratified Saving and Violation}

\begin{figure*}[!t]
\centering
\includegraphics[width=0.98\textwidth]{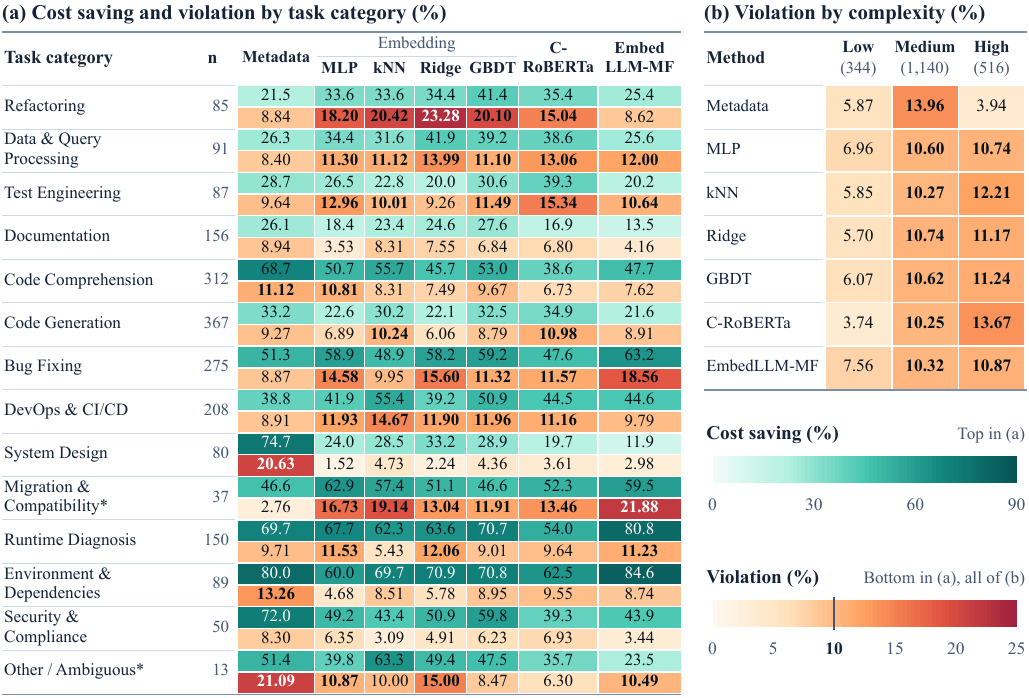}
\caption{Stratified saving and violation by method, averaged over five test
splits. Bold rates exceed the $10\%$ violation budget. Starred categories
($n<50$) are descriptive only.}
\label{fig:strat-heatmap}
\end{figure*}

Figure~\ref{fig:strat-heatmap} breaks down the results of seven learned
routers by task category and request complexity. Panel (a) reports cost
savings and violation rates by category, ordered by decreasing Oracle
reference share as in Figure~\ref{fig:route-vs-oracle}. Panel (b) reports
violation rates by complexity tier.
Cost savings tend to be lower in categories where the Oracle selects the
reference model more often. For six of the seven routers in
Figure~\ref{fig:strat-heatmap}(b), violation rates rise with request
complexity. For Metadata, the violation rate peaks at $13.96\%$ for
medium-complexity requests and falls to $3.94\%$ for high-complexity requests.

\subsection{Metadata Input Across Fitters}
\label{app:meta-fitters}

We fit the structured metadata
input with each of the four function classes used for the embedding routers
(Table~\ref{tab:meta-fitters}); every fitter slightly exceeds its
embedding-input counterpart.

\begin{table}[!t]
\centering
{\small
\begin{tabular}{@{}lcc@{}}
\toprule
Fitter & Metadata input & Embedding input \\
\midrule
Ridge & .878 & .856 \\
GBDT  & .876 & .866 \\
kNN   & .867 & .859 \\
MLP   & .875 & .857 \\
\bottomrule
\end{tabular}
}
\caption{AIQ by input and fitter (mean over five splits).}
\label{tab:meta-fitters}
\end{table}

\subsection{Semantic Probing and Neighbor-Label Divergence}

\textbf{Semantic probing (Section~\ref{sec:cost-capability}).} To
test whether request semantics carry task-category structure, we
train an SVM (RBF kernel, $C{=}10$) on the frozen, standardized e5 request
embedding to predict the request category, under the same 70/30 stratified
split as the main experiments, averaged over the five split seeds and
compared to a most-frequent-class majority baseline. The classifier attains
$0.600\pm0.020$ accuracy against a $0.184$ baseline. The front-end router
results in Table~\ref{tab:main} of the main paper show that this signal
does not translate into routing gains.

\textbf{Neighbor-label divergence (Section~\ref{sec:cost-capability}).}
To test whether semantic proximity narrows \emph{model} demand, we measure
how the minimal sufficient model varies within a request's semantic
neighborhood. For each request we retrieve its $20$ nearest neighbors by
cosine similarity in the frozen embedding space and compute the Shannon
entropy (in bits) of their minimal-sufficient-model labels; we report the
mean over all $2{,}000$ requests. Neighborhoods carry $1.44$ bits of label
entropy on the $384$-dimensional MiniLM embedding and $1.47$ bits on the
higher-capacity $768$-dimensional e5 embedding, against a $1.66$-bit global
marginal---so semantic neighbors span nearly the full demand distribution
regardless of encoder.

\subsection{Truncation Robustness}

\textbf{Encoding the request text (Section~\ref{sec:cost-capability}).}
We probe two axes governing how the request text is encoded: the positional
allocation of a fixed token budget and the choice of encoder. Holding the
budget at $256$ tokens, we vary the allocation among head, tail, and an even
split across both ends; across both the MiniLM ($384$-d) and e5 ($768$-d)
encoders the allocation perturbs AIQ by at most about one standard deviation
with no consistent direction (Table~\ref{tab:truncation}), and extending the e5
budget to its native $512$ tokens changes no cell by more than $0.008$. The
change that does register comes from the encoder: under the shared $256$-token
budget e5 raises Ridge AIQ from $0.856$--$0.862$ to $0.869$--$0.871$, narrowing
the gap to the metadata router
(Table~\ref{tab:main} of the main paper). Within the range we probe, embedding-router AIQ
reflects the encoder's learned representation more than the quantity or
positional coverage of the encoded request text; the lower AIQ of EmbedLLM-MF
($0.849$, Table~\ref{tab:tunable}) likewise follows from its
matrix-factorization head rather than the e5 encoder it employs.

\begin{table}[!t]
\centering
{\small
\setlength{\tabcolsep}{6pt}
\begin{tabular}{@{}l ccc@{}}
\toprule
 & Head & Tail & Split \\
\midrule
\multicolumn{4}{@{}l}{\emph{MiniLM ($384$-d), $256$-token budget}} \\
Ridge & .856\std{.007} & .860\std{.009} & .862\std{.005} \\
kNN   & .859\std{.009} & .859\std{.006} & .863\std{.007} \\
MLP   & .857\std{.011} & .869\std{.008} & .866\std{.006} \\
GBDT  & .866\std{.010} & .866\std{.004} & .869\std{.008} \\
\midrule
\multicolumn{4}{@{}l}{\emph{e5 ($768$-d), $256$-token budget}} \\
Ridge & .869\std{.007} & .871\std{.008} & .871\std{.008} \\
kNN   & .866\std{.010} & .871\std{.007} & .866\std{.008} \\
MLP   & .867\std{.008} & .866\std{.009} & .866\std{.006} \\
GBDT  & .871\std{.006} & .869\std{.009} & .870\std{.003} \\
\midrule
\multicolumn{4}{@{}l}{\emph{e5 ($768$-d), $512$-token budget}} \\
Ridge & .871\std{.006} & .871\std{.006} & .871\std{.005} \\
kNN   & .865\std{.008} & .863\std{.005} & .865\std{.006} \\
MLP   & .869\std{.007} & .865\std{.007} & .870\std{.008} \\
GBDT  & .873\std{.009} & .870\std{.007} & .875\std{.005} \\
\bottomrule
\end{tabular}
}
\caption{Embedding-router AIQ across encoders, token budgets, and token
allocations (mean $\pm$ sample standard deviation over five stratified splits).}
\label{tab:truncation}
\end{table}

\bibliography{references}

\end{document}